%% file: main.tex
\pdfoutput=1
\documentclass[10pt,twocolumn,letterpaper]{article}
\usepackage{preprint}
\usepackage[T1]{fontenc}
\input{math_commands}

\usepackage{colortbl}
\usepackage{pifont}
\DeclareRobustCommand{\tableyes}{\textcolor{green!50!black}{\ding{51}}}
\DeclareRobustCommand{\tableno}{\textcolor{red!75!black}{\ding{55}}}
\usepackage{tikz}
\usetikzlibrary{arrows.meta}

\definecolor{linkblue}{rgb}{0.21,0.49,0.74}
\usepackage[pagebackref,breaklinks,colorlinks,allcolors=linkblue,hypertexnames=false]{hyperref}
\title{Global Time, Local Blocks:\texorpdfstring{\\}{ }%
Generating Minute-Long Videos from Action Schedules}
\definecolor{headerurl}{RGB}{208,25,66}
\author{%
Yang Chen$^{1}$ \qquad Chengsong Qu$^{1}$ \qquad Runting Li$^{1}$\\[0.15em]
Xuemei Zhou$^{2}$ \qquad Teng Long$^{3}$ \qquad Vincent Tao Hu$^{1}$\\[0.45em]
{\normalsize $^{1}$~School of Software Engineering, Huazhong University of Science and Technology}\\[0.1em]
{\normalsize $^{2}$~Centrum voor Wiskunde en Informatica (CWI)} \qquad
{\normalsize $^{3}$~University of Trento}\\[0.55em]
{\small Project Page: {\hypersetup{urlcolor=headerurl}\url{https://vibe-hust.github.io/timeweave_page/}}}\\[-0.05em]
{\small Code: {\hypersetup{urlcolor=headerurl}\url{https://github.com/vibe-hust/timeweave_code}}}}
\hypersetup{pdftitle={\thetitle},pdfauthor={Yang Chen, Chengsong Qu, Runting Li, Xuemei Zhou, Teng Long, Vincent Tao Hu}}
\makeatletter
\newcommand{\PublicEmailFootnote}{%
  \begingroup
  \renewcommand{\@makefntext}[1]{\noindent##1}%
  \footnotetext{Emails: Yang Chen (\href{mailto:chenyang4719@gmail.com}{\texttt{chenyang4719@gmail.com}}), Vincent Tao Hu (\href{mailto:taohu620@gmail.com}{\texttt{taohu620@gmail.com}}).}%
  \endgroup
}
\makeatother

\input{reference-names}
\begin{document}

\maketitle
\PublicEmailFootnote

\begin{abstract}
Generating long videos from action schedules requires each action to occur within its
prescribed interval, preserve intended overlaps with other actions, and remain
attached to the correct participant throughout a minute-long rollout.
Rolling video generators receive only a single prompt or a sequence of prompt
switches, while interval-conditioned models are limited to short
bidirectional clips. We introduce \emph{TimeWeave}, which generates long videos
from explicit event timelines with a few-step causal generator distilled on
10-second sequences. Two parameter-free conditioning mechanisms connect this
short-sequence training to minute-long inference.
\emph{Rolling Timeline Conditioning} (RTC) supplies each generation block with
the actions whose intervals intersect a window around it, keeping their
original intervals on a global timeline so that ongoing and concurrent actions
are neither clipped nor rescaled. \emph{Global Context Anchoring} (GCA) keeps
scene and identity descriptions untimed and lets them share one softmax with
the interval-conditioned actions, so persistent context remains available
throughout the rollout. On 128 one-minute event timelines, TimeWeave achieves the
best scores on all automatic metrics, improving the Temporal-Following Score
from 0.564 to 0.610 and temporal localization mIoU from 0.200 to 0.251 over the
strongest baseline, and human raters rank it above Self-Forcing and LongLive
in event fulfillment, timing, continuity, and visual quality. Code and video examples are available at \url{https://vibe-hust.github.io/timeweave_page/}.
\end{abstract}

\addtocontents{toc}{\protect\noindent\protect\textbf{Main Paper}\protect\par\protect\nopagebreak\protect\smallskip}
\input{0_intro}
\input{1_related}
\input{2_method}
\input{3_exp}
\input{4_conclusion}

{
\small
\bibliographystyle{plainnat}
\bibliography{references}
}

\clearpage
\setcounter{page}{1}
\onecolumn
\raggedbottom
\suppressfloats[t]
\begingroup
\centering
\Large
\textbf{\thetitle}\par
\vspace{0.5em}
Supplementary Material\par
\vspace{1.0em}
\endgroup
\appendix
\setcounter{table}{0}
\setcounter{figure}{0}
\renewcommand{\thetable}{S\arabic{table}}
\renewcommand{\thefigure}{S\arabic{figure}}
\renewcommand{\theHtable}{supp.\arabic{table}}
\renewcommand{\theHfigure}{supp.\arabic{figure}}
\input{5_supp}

\end{document}

%% file: math_commands.tex
\usepackage{amsmath,amsfonts,bm}

\def\eqref#1{Equation~(\ref{#1})}

\def\1{\bm{1}}

\DeclareMathAlphabet{\mathsfit}{\encodingdefault}{\sfdefault}{m}{sl}
\SetMathAlphabet{\mathsfit}{bold}{\encodingdefault}{\sfdefault}{bx}{n}

%% file: 0_intro.tex
\section{Introduction}
\label{sec:intro}

Video diffusion models now synthesize realistic clips of a few seconds from
text~\citep{ho2022vdm,blattmann2023svd,yang2025cogvideox,kong2024hunyuanvideo,wan2025wan}.
Extending them to minute-long narratives raises three coupled challenges:
generating far beyond the training horizon, controlling \emph{what} happens
\emph{when} at a fine temporal granularity, and preventing errors from
accumulating as the rollout grows. Consider a one-minute video in which
person~A pours coffee from 6 to 14 seconds while person~B reads a newspaper
from 4 to 30 seconds: each action must occur within its interval, preserve
intended overlap, and stay attached to the right participant across the minute.
We study \emph{long video generation from action schedules}.

Existing approaches to long video generation follow two main directions. The
first builds on a strong short-clip generator and extends it by continuation,
hierarchical synthesis, or noise
rescheduling~\citep{villegas2023phenaki,yin2023nuwaxl,henschel2024streamingt2v,qiu2024freenoise,kim2024fifo}.
The second converts a pretrained short-clip model into a causal generator that
rolls out block by block on top of its own cached
history~\citep{chen2024diffusionforcing,yin2025causvid,huang2025selfforcing,yang2025longlive,teng2025magi1,chen2025skyreelsv2}.
Training directly on minute-long videos would be the most direct solution, but
the quadratic cost of full spatiotemporal attention makes it impractical;
rolling post-training on short sequences, as in
Self-Forcing~\citep{huang2025selfforcing} and
LongLive~\citep{yang2025longlive}, offers a far more affordable path and is the
setting we adopt.

Yet visual horizon extension alone does not yield structured narrative control.
Causal rollouts achieve scalability by restricting visual self-attention to a
local block and a rolling cache, whereas existing text conditioning remains
coarse: a single prompt cannot schedule multiple events, and discrete prompt
switching~\citep{yang2025longlive} partitions time into disjoint segments that
reset context at switch boundaries, sever actions spanning blocks, and conflate
concurrent participants. Continuous interval encodings~\citep{wu2025mint,shu2026tie}
bind captions to overlapping spans, yet naively distilling an
interval-conditioned model into a causal student fails at minute scale:
off-interval actions crowd cross-attention, and full-rollout persistent spans
distort positional response.

We introduce \emph{TimeWeave} to address both issues. A language-model agent
converts a narrative prompt into a structured timeline separating
time-invariant scene and participant anchors from subject-bound timed actions,
rather than inferring persistence from span. Next, we distill a few-step causal
student from a bidirectional interval-conditioned teacher solely on 10-second
clips~\citep{yin2025causvid,huang2025selfforcing}, bridged to minute-long
inference by two parameter-free mechanisms. \emph{Rolling Timeline
Conditioning} (RTC) decouples \emph{which} actions enter each block from
\emph{where} they sit in time, pruning actions outside a sliding window $W_k$
while preserving unclipped, unscaled global intervals for active and
overlapping spans. \emph{Global Context Anchoring} (GCA) routes persistent
anchors through untimed logits in the same softmax as interval-modulated
actions, preserving scene and identity context throughout.

On 128 one-minute event timelines, TimeWeave, trained only on 10-second
sequences, achieves the best scores on all automatic metrics, improving the
Temporal-Following Score from 0.564 to 0.610 and temporal localization mIoU
from 0.200 to 0.251 over the strongest baseline, LongLive
Interactive~\citep{yang2025longlive} (Table~\ref{tab:demo_main_results}).
In a human study, raters also rank TimeWeave above Self-Forcing and LongLive in
event fulfillment, timing, continuity, and visual quality
(Table~\ref{tab:user_study}), and removing RTC reduces the
Temporal-Following Score from 0.610 to 0.476 (Table~\ref{tab:ablation}).

\noindent In summary, our contributions are:
\begin{itemize}
\item We formulate long video generation from action schedules and present TimeWeave, coupling
agent-structured timelines with a causal generator distilled on short clips for
minute-long rollouts.
\item We identify the two-scale positional mismatch between short-clip interval
encoding and long causal rollouts, and resolve it with Rolling Timeline
Conditioning and Global Context Anchoring---two parameter-free mechanisms whose
local-clip isomorphism we establish analytically and verify empirically.
\item We construct a 60-second benchmark of single- and multi-subject timelines with temporal
localization metrics and show, through automatic metrics, a human study, and
ablations, that TimeWeave follows event timelines more faithfully than existing
long video generators.
\end{itemize}

%% file: 1_related.tex
\section{Related Work}
\label{sec:related}

\paragraph{Video Diffusion Models.}
Diffusion models have become the dominant approach to video
synthesis. Early video diffusion models extend image U-Nets with temporal
layers~\citep{ho2022vdm}, and latent formulations scale training to large
datasets~\citep{blattmann2023svd}. Recent systems adopt diffusion
transformers~\citep{peebles2023dit} with full spatiotemporal attention over a
compressed video latent, including CogVideoX~\citep{yang2025cogvideox},
HunyuanVideo~\citep{kong2024hunyuanvideo}, and Wan~\citep{wan2025wan,wan2025wan22};
the latter two use flow matching~\citep{lipman2023flowmatching}. Because full
attention scales quadratically with frame count, these models jointly denoise
5--10\,s clips and cannot be trained directly at minute scale; we distill our
causal generator from an interval-conditioned Wan2.2-TI2V-5B~\citep{wan2025wan22}
teacher.

\paragraph{Extending short-clip generators.}
One line of work extends a pretrained short-clip generator without changing
its bidirectional formulation. Phenaki~\citep{villegas2023phenaki} generates
variable-length videos from a sequence of prompts with a masked token model,
and NUWA-XL~\citep{yin2023nuwaxl} synthesizes long videos hierarchically
through coarse-to-fine diffusion. StreamingT2V~\citep{henschel2024streamingt2v}
extends videos chunk by chunk with short- and long-term memory modules, while
FreeNoise~\citep{qiu2024freenoise} and FIFO-Diffusion~\citep{kim2024fifo} reach
longer horizons in a training-free manner through noise rescheduling and
diagonal denoising, respectively.

\paragraph{Autoregressive video diffusion.}
A second line converts video diffusion into causal, block-wise generation.
Diffusion Forcing~\citep{chen2024diffusionforcing} trains sequence models with
independently sampled per-token noise levels, and Rolling
Diffusion~\citep{ruhe2024rolling} denoises a sliding window with noise levels
that increase toward later frames; MaskFlow~\citep{fuest2025maskflow} applies
related ideas with discrete flows. CausVid~\citep{yin2025causvid} distills a
bidirectional teacher into a few-step causal student through ODE
initialization and distribution matching~\citep{yin2024dmd}, and
Self-Forcing~\citep{huang2025selfforcing} closes the train--test gap by
training on self-generated histories with KV caching.
LongLive~\citep{yang2025longlive} extends streaming generation to minute-long
videos through long-video tuning, short-window attention, and KV recaching at
prompt switches, and LongLive-2.0~\citep{chen2026longlive2} improves the
efficiency of this setting. Large-scale systems such as
MAGI-1~\citep{teng2025magi1} and SkyReels-V2~\citep{chen2025skyreelsv2} adopt
chunk-wise autoregressive or diffusion-forcing generation, and
FramePack~\citep{zhang2025framepack} compresses visual history to reduce
drift. While these methods stabilize long visual rollouts, they rely on coarse
single-prompt or segment-switched text; TimeWeave instead makes fine-grained
timeline conditioning locally isomorphic to short-clip causal distillation.

\paragraph{Positional extrapolation.}
Length extension has also been studied via rotary position
embeddings~\citep{su2024roformer}: YaRN~\citep{peng2024yarn} and
LongRoPE~\citep{ding2024longrope} interpolate frequencies,
StreamingLLM~\citep{xiao2024streamingllm} bounds cached positions,
RIFLEx~\citep{zhao2025riflex} adjusts temporal frequency to curb repetition,
and Infinity-RoPE~\citep{yesiltepe2026infinityrope} re-anchors visual frames.
Whereas these works modify visual token positions, TimeWeave preserves global
text--video coordinates without time rescaling or frequency modification.

\paragraph{Temporal and Multi-Event Control.}
Multi-prompt methods assign successive prompts to disjoint segments:
MEVG~\citep{oh2024mevg} and DiTCtrl~\citep{cai2024ditctrl} smooth prompt
transitions without retraining, VideoDirectorGPT~\citep{lin2024videodirectorgpt}
plans multi-scene scripts with an LLM, and LongLive~\citep{yang2025longlive}
switches prompts during streaming generation, but ordered segments cannot
schedule overlapping multi-subject spans independently. Interval-conditioned
models make timing explicit on short bidirectional clips: MinT~\citep{wu2025mint}
uses rescaled rotary embeddings with separate temporal and global
cross-attention layers, while TIE~\citep{shu2026tie} encodes overlapping spans
via duration-normalized rotary interval encoding (RoTE).
Table~\ref{tab:method_capabilities} contrasts these formulations: TimeWeave
unifies continuous, overlapping intervals with causal KV-cached rollouts by
locally routing global-time actions (RTC) alongside untimed persistent anchors
in one shared softmax (GCA).
\begin{table}[t]
\caption{\textbf{TimeWeave unifies start/end interval conditioning, overlapping
events, and causal KV-cached generation.} \tableyes{} and \tableno{} indicate
whether each method's original formulation provides the mechanism.}
\label{tab:method_capabilities}
\centering
\small
\setlength{\tabcolsep}{3pt}
\renewcommand{\arraystretch}{1.1}
\begin{tabular}{@{}lcccc@{}}
\toprule
\textbf{Method} &
\shortstack{\textbf{Separate}\\\textbf{event}\\\textbf{prompts}} &
\shortstack{\textbf{Start/end}\\\textbf{intervals}} &
\shortstack{\textbf{Event}\\\textbf{overlap}} &
\shortstack{\textbf{Causal}\\\textbf{KV cache}} \\
\midrule
Self Forcing~\citep{huang2025selfforcing} &
\tableno{} & \tableno{} & \tableno{} & \tableyes{} \\
\shortstack[l]{LongLive 1.0~\citep{yang2025longlive}\\(interactive)} &
\tableyes{} & \tableno{}\textsuperscript{a} & \tableno{} & \tableyes{} \\
MinT~\citep{wu2025mint} &
\tableyes{} & \tableyes{} & \tableno{}\textsuperscript{b} & \tableno{} \\
TIE~\citep{shu2026tie} &
\tableyes{} & \tableyes{} & \tableyes{} & \tableno{} \\
\midrule
\textbf{TimeWeave (ours)} &
\tableyes{} & \tableyes{} & \tableyes{} & \tableyes{} \\
\bottomrule
\end{tabular}
\par\smallskip
\begin{minipage}{\columnwidth}
\footnotesize
\textsuperscript{a}LongLive changes the active prompt at a switching point;
it does not encode each event's complete start/end interval in
cross-attention.
\textsuperscript{b}MinT's time rescaling assigns each frame to one
sequential event interval, without independent schedules for concurrent
events.
\end{minipage}
\end{table}

%% file: 2_method.tex
\section{Method}
\label{sec:method}

TimeWeave generates minute-long videos from explicit event timelines using a
few-step causal generator distilled solely on short clips. We first motivate
the conditioning design (Section~\ref{sec:method_preliminaries}), then define
agent-constructed timelines (Section~\ref{sec:method_timeline}) and introduce
Rolling Timeline Conditioning (Section~\ref{sec:method_rtc}) and Global
Context Anchoring (Section~\ref{sec:method_gca}), followed by short-clip causal
distillation and inference (Section~\ref{sec:method_distill}).

\subsection{Motivation: conditioning beyond the training horizon}
\label{sec:method_preliminaries}

\begin{figure}[!t]
\centering
\includegraphics[width=\columnwidth]{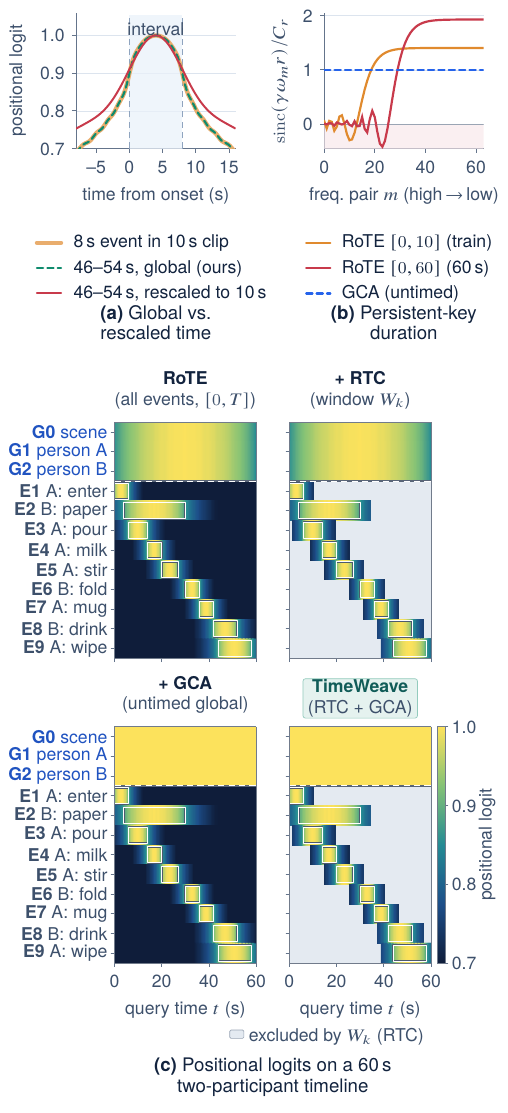}
\caption{\textbf{TimeWeave preserves short-clip positional geometry on minute-long
rollouts by locally filtering global-time actions and keeping persistent
context untimed.}
Pre-softmax positional logits under uniform content: (a) global vs.\ rescaled
action timing, (b) persistent-key duration modulation across rotary
frequencies, and (c) resulting responses across a 60\,s two-participant
timeline (white boxes: prescribed intervals; light gray: excluded by $W_k$).}
\label{fig:synthetic_positional_bias}
\end{figure}

Extending interval cross-attention from 10-second training clips to a
60-second causal rollout creates different problems for transient actions
and persistent context. Actions need their original timing and a relevant
local context, while scene and identity descriptions must remain available
throughout the video. Figure~\ref{fig:synthetic_positional_bias} isolates these
requirements through pre-softmax positional logits under uniform text content.
The following analysis motivates the two conditioning mechanisms before we
define the event representation and generation procedure.

We build on an interval-conditioned video diffusion model~\citep{shu2026tie},
where concatenated text descriptions pass their intervals $[s,e]$ to their
tokens. For a video query $\mathbf q$ at physical time $\tau$ and a text
key--value pair $(\mathbf k,\mathbf v)$, cross-attention encodes $\mathbf q$
with RoPE~\citep{su2024roformer} and $\mathbf k$ with rotary interval encoding
(RoTE), leaving $\mathbf v$ unchanged:
\begin{equation}
\ell_{\mathrm{int}}(\mathbf q,\mathbf k;\tau,[s,e])
=\frac{\bigl(\mathbf{R}(\tau)\mathbf q\bigr)^{\!\top} \mathbf{R}(c)\,\mathbf{D}(r)\,\mathbf k}{\sqrt d},
\label{eq:interval_logit}
\end{equation}
where $c=(s+e)/2$ and $r=(e-s)/2$ are the interval center and half-length.
Across $M=d/2$ rotary frequency pairs $\{\omega_m\}_{m=0}^{M-1}$ with temporal
scale $\gamma$, $\mathbf{R}(t)$ rotates pair $m$ by $\gamma\omega_m t$ and
$\mathbf{D}(r)$ scales it by the mean-normalized sinc kernel
$d_m(r)=\operatorname{sinc}(\gamma\omega_m r)/C_r$, where
$C_r=\frac{1}{M}\sum_{n=0}^{M-1}\operatorname{sinc}(\gamma\omega_n r)$
(Appendix~\ref{sec:interval_architecture}). Since
$\mathbf{R}(\tau)^{\top}\mathbf{R}(c)=\mathbf{R}(c-\tau)$, the logit depends on
time only through the offset $c-\tau$ and half-length $r$. Under unit-energy,
content-matched query--key pairs, \eqref{eq:interval_logit} reduces to the pure
positional response
$S(\tau;[s,e])=\frac{1}{M}\sum_{m=0}^{M-1}\cos\bigl(\gamma\omega_m(c-\tau)\bigr)d_m(r)$,
plotted in Figure~\ref{fig:synthetic_positional_bias} to isolate positional
geometry.

\paragraph{Two-scale breakdown on long rollouts.}
Suppose a causal student is distilled on short clips of horizon
$T_{\mathrm{train}}$ ($10$\,s) and rolled out to $T\gg T_{\mathrm{train}}$
($60$\,s). Evaluating $S(\tau;[s,e])$ reveals opposing failure modes for
transient actions and persistent scene and identity descriptions:
\emph{(i) Transient actions.} Individual actions typically satisfy
$2r\lesssim T_{\mathrm{train}}$. Because $S(\tau;[s,e])$ is shift-invariant in
$(\tau,s,e)$, keeping unscaled global time gives a late action (e.g.,
$46$--$54$\,s) the exact onset and offset sharpness learned inside a $10$\,s
clip, whereas rescaling $[0,T]\!\to\![0,T_{\mathrm{train}}]$ contracts
$r\mapsto(T_{\mathrm{train}}/T)r$ and blurs its boundaries
(Figure~\ref{fig:synthetic_positional_bias}a). Yet $S(\tau;[s,e])$ decays only
to a positive baseline ($\approx 0.75$) outside $[s,e]$ rather than zero;
passing all $N$ actions in a timeline to every block therefore accumulates $\mathcal O(N)$
off-interval competitors in the softmax denominator
(Figure~\ref{fig:synthetic_positional_bias}c, top-left).
\emph{(ii) Persistent invariants.} Scene and identity descriptions hold across
the entire video regardless of $T$. Encoding them as a bounded span $[0,T]$
sets $r=T/2$, inflating $r$ sixfold at $T=60$\,s and driving $d_m(T/2)$ far
outside its $T_{\mathrm{train}}$ calibration---including mid-frequency sign
inversions (Figure~\ref{fig:synthetic_positional_bias}b)---which depresses
persistent logits toward $\tau=0$ and $\tau=T$
(Figure~\ref{fig:synthetic_positional_bias}c, top row).

\begin{figure*}[tp]
\centering
\includegraphics[width=\textwidth]{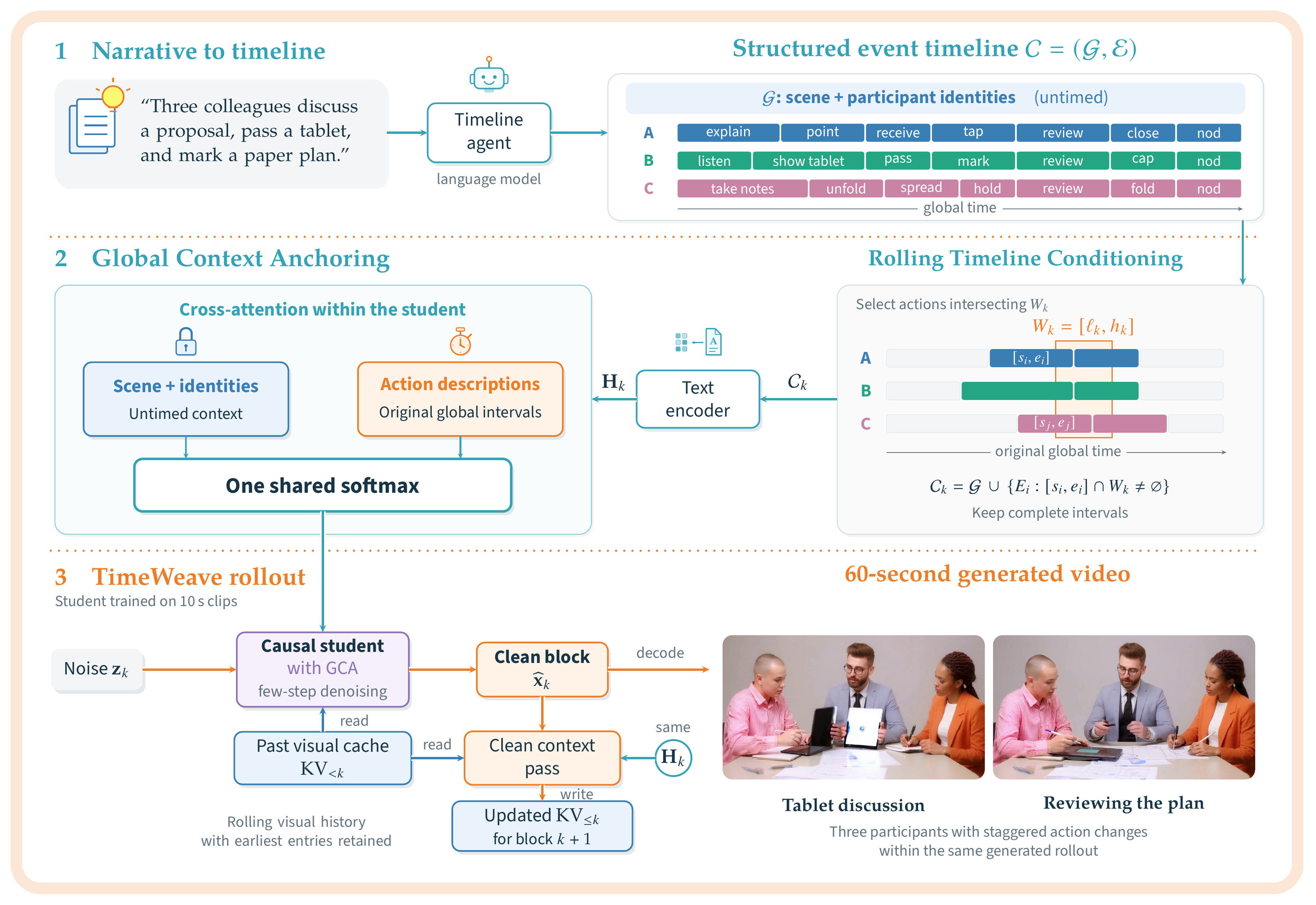}
\caption{\textbf{TimeWeave bridges 10-second causal distillation and minute-long
timeline following with two parameter-free conditioning mechanisms.}
\emph{(1) Narrative to timeline:} A language-model agent constructs persistent
scene and identity descriptions and participant-specific action intervals.
\emph{(2) Conditioning:} RTC selects actions intersecting $W_k$ before text
encoding, preserving complete global intervals; GCA combines untimed context
and interval-conditioned actions in one shared softmax inside the student.
\emph{(3) Causal rollout:} The student denoises each block using the current
condition and retained visual cache. A clean context pass uses the same
condition and writes the cache for the next block. The example shows three
participants with staggered action changes.}
\label{fig:method_overview}
\end{figure*}

\paragraph{Full-timeline synthesis and local-clip isomorphism.}
Figure~\ref{fig:synthetic_positional_bias}c visualizes how both mechanisms
interact on a 60\,s two-participant script with three persistent anchors
(\textsf{G0}--\textsf{G2}) and nine sequential or concurrent actions
(\textsf{E1}--\textsf{E9}, prescribed spans in white boxes). Native RoTE
(top-left) suffers simultaneously from persistent-row droop toward $\tau=0,60$\,s
and dense off-interval action competition across the minute. Adding RTC alone
(top-right) excludes actions disjoint from a local window $W_k$ around the current
generation block prior to text encoding
(light-gray cells) while keeping unclipped global profiles on overlapping spans
such as \textsf{E2} ($4$--$30$\,s) and \textsf{E3}--\textsf{E5}, yet leaves
\textsf{G0}--\textsf{G2} attenuated at both ends; adding GCA alone
(bottom-left) restores a flat unit response ($1.0$) on
\textsf{G0}--\textsf{G2} without removing distant-action crowding. Combining
both in TimeWeave (bottom-right) achieves \emph{local-clip isomorphism}: each
causal block attends only to locally active global-time spans (Section~\ref{sec:method_rtc})
alongside stationary, $T$-independent persistent anchors in one shared softmax
(Section~\ref{sec:method_gca}).
Figure~\ref{fig:method_overview} summarizes how these mechanisms fit into the
causal generator; we next define its timeline inputs and each mechanism.

\subsection{Problem formulation and event timelines}
\label{sec:method_timeline}

A video of duration $T$ seconds is specified by an event timeline
$\mathcal C=(\mathcal G,\mathcal E)$. The persistent set
$\mathcal G=\{g_j\}_{j=1}^{M}$ contains a scene description and one
appearance description per participant; these hold for the entire video
and carry no interval. The action set
$\mathcal E=\{(u_i,d_i,s_i,e_i)\}_{i=1}^{N}$ contains, for each action, a
participant identifier $u_i$, a self-contained description $d_i$ of a
visible action, and its prescribed interval $[s_i,e_i]\subseteq[0,T]$ in
seconds. Actions may be sequential, concurrent, or staggered, expressing joint
interactions via time-aligned actions across tracks. Generating videos from these timelines
requires each action to occur on the right participant within its interval
while scene and identities remain consistent; video time is distinct from
diffusion noise level.

\paragraph{From narratives to timelines.}
A language-model agent converts a narrative prompt into $\mathcal C$,
separating scene and appearance facts from dynamics, decomposing dynamics into
observable subject-explicit actions, and placing them on the timeline with
intended order and concurrency. Persistent and action descriptions receive
explicit role tags rather than duration heuristics. Short training clips
and minute-long test prompts share this decomposition, aligning text
distributions without a separate trained rewriter
(Appendix~\ref{sec:agent_recaptioning}).

\subsection{Rolling Timeline Conditioning}
\label{sec:method_rtc}

The generator produces the video block by block. Let block $k$ cover the
interval $B_k=[a_k,b_k]$ on the global timeline, from the start of its first
latent to the end of its last. RTC supplies block $k$ with a condition
$\mathcal C_k$ built from a window
\begin{equation}
W_k=[\ell_k,h_k]=\bigl[\max(0,a_k-\rho),\;\min(T,b_k+\rho)\bigr],
\label{eq:rtc_window}
\end{equation}
where the margin $\rho\ge 0$ adds nearby past and future context. The
condition contains every persistent description and every action whose
interval intersects the window:
\begin{equation}
\mathcal C_k=\mathcal G\;\cup\;\{(u_i,d_i,s_i,e_i)\in\mathcal E:\;
e_i\ge \ell_k,\ s_i\le h_k\}.
\label{eq:rtc_selection}
\end{equation}
Selection uses full intervals, keeping ongoing spans active and selecting
overlapping actions together.

\paragraph{Global timeline.}
Selected actions keep their original intervals $[s_i,e_i]$, and video
queries keep their global times $\tau_j$; neither is clipped to $W_k$ nor
rescaled to the training horizon. Window edges therefore never become
artificial action boundaries. By the relative-offset form of
\eqref{eq:interval_logit}, shifting a query and an action by a common $\Delta$
leaves the logit unchanged:
\begin{equation}
\ell_{\mathrm{int}}(\mathbf q,\mathbf k;\tau+\Delta,[s+\Delta,e+\Delta])
=\ell_{\mathrm{int}}(\mathbf q,\mathbf k;\tau,[s,e]).
\label{eq:time_translation}
\end{equation}
For fixed content features, an action late in a long video thus receives
the same positional profile as an action of equal duration inside a
training clip, whereas rescaling time to the training horizon would shrink
its duration and blur its boundaries
(Figure~\ref{fig:synthetic_positional_bias} a and c). The global timeline
preserves the frame--action offsets that the student saw during training;
RTC restricts the set of attended actions so that the text condition of
each block resembles a training-length timeline. Since changing selected subsets and cached history also alters content
features, \eqref{eq:time_translation} is positional and verified empirically.

\paragraph{Text encoding.}
Selection precedes text encoding, keeping text length bounded for any video
duration; persistent descriptions and selected actions are repacked in source
order, with $\mathcal C_k$ fixed across block denoising and cache update.
Each block retains persistent context, complete intervals for cross-block
actions, and past visual outcomes in the rolling cache.

\subsection{Global Context Anchoring}
\label{sec:method_gca}

RTC decides which actions are visible; GCA decides how persistent
descriptions are represented. Instead of assigning them an interval, GCA
removes temporal encoding from their logits while keeping them in the same
attention as the actions. Let $\mathcal K_g$ and $\mathcal K_e$ index the
text tokens of persistent descriptions and selected actions. For a video
query at time $\tau$,
\begin{equation}
\begin{aligned}
\ell_{g,n}&=\frac{\mathbf q^{\top}\mathbf k_n}{\sqrt d},
&& n\in\mathcal K_g,\\
\ell_{e,n}&=\ell_{\mathrm{int}}\bigl(\mathbf q,\mathbf k_n;\tau,[s_n,e_n]\bigr),
&& n\in\mathcal K_e,\\
\mathbf o&=\sum_{n\in\mathcal K_g\cup\mathcal K_e}
\operatorname{softmax}\bigl([\boldsymbol\ell_g;\boldsymbol\ell_e]\bigr)_n\,\mathbf v_n .
\end{aligned}
\label{eq:gca_cross_attention}
\end{equation}
Persistent logits involve neither $\tau$ nor any interval, so their
positional contribution is constant over the rollout and independent of
$T$; no duration modulation is applied
(Figure~\ref{fig:synthetic_positional_bias}b,c). Actions retain native
RoTE. Both groups share a single softmax, so persistent and timed
descriptions compete for the same attention mass within one layer, unlike
designs that process global and temporal captions in separate
cross-attention layers~\citep{wu2025mint}.

GCA reuses the backbone's query, key, and value projections and adds no
parameters. It is implemented exactly as one standard attention call by
concatenating features: the query becomes $[\mathbf q,\mathbf{R}(\tau)\mathbf q]$,
a persistent key becomes $[\mathbf k,\mathbf 0]$, an action key becomes
$[\mathbf 0,\mathbf{R}(c)\mathbf{D}(r)\mathbf k]$, values are zero-padded to the same width,
and the softmax scale stays $1/\sqrt d$ of the original head width. This
avoids materializing dense logits. Without GCA, persistent descriptions are
encoded by native RoTE with support $[0,T]$, which is the configuration
removed in our ablation (Table~\ref{tab:ablation}).

\subsection{Causal distillation and long-rollout inference}
\label{sec:method_distill}

\paragraph{Short-sequence causal distillation.}
We distill a causal student from the frozen bidirectional interval-conditioned
teacher solely on short sequences. The student shares the teacher's weights and
architecture, replacing bidirectional video attention with block-causal
self-attention and native persistent-text RoTE with GCA, while the teacher and
auxiliary score model keep native interval encoding for all descriptions
(Table~\ref{tab:training_roles}). Following CausVid~\citep{yin2025causvid} and
Self-Forcing~\citep{huang2025selfforcing}, training proceeds in two stages
(Appendix~\ref{sec:training_inference_details}): we first update all student
parameters by regressing clean endpoints from independently noised blocks along
guided teacher ODE trajectories, and then fine-tune the student with LoRA
adapters~\citep{hu2022lora} on KV-cached rollouts via distribution matching
distillation~\citep{yin2024dmd} with the frozen teacher and a LoRA
flow-matching~\citep{lipman2023flowmatching} score network.

\paragraph{Long-rollout inference.}
At inference, the student generates the video block by block with a few
denoising steps per block, far beyond the training horizon. Each block
receives its RTC condition $\mathcal C_k$. After a block is generated, a
context pass with the same condition writes its keys and values to a
rolling visual cache, whose earliest entries are retained as an attention
sink~\citep{xiao2024streamingllm}. Text--video cross-attention keeps the
global timeline throughout.

%% file: 3_exp.tex
\section{Experiments}
\label{sec:experiments}

\begin{table*}[t]
\caption{\textbf{TimeWeave outperforms all baselines on every metric across 128
one-minute event timelines, with the largest gains in action presence and
temporal localization.} Time mIoU scores missing actions as zero, whereas
Loc.\ mIoU averages over localized actions (1,276 adjacent pairs). Bold: best;
underlined: second best.}
\label{tab:demo_main_results}
\centering
\small
\setlength{\tabcolsep}{4.5pt}
\renewcommand{\arraystretch}{1.1}
\begin{tabular}{@{}lrrrrrrrr@{}}
\toprule
\textbf{Method} &
\textbf{TFS} &
\textbf{CLIP} &
\textbf{InternVideo2} &
\textbf{MR (\%)} &
\textbf{AP (\%)} &
\textbf{JS (\%)} &
\textbf{Time mIoU} & \textbf{Loc.\ mIoU} \\
\midrule
Self-Forcing~\citep{huang2025selfforcing} & 0.3824 & 0.2421 & 0.0266 & 51.95 & 57.04 & 6.64 & 0.0916 & 0.1793 \\
LongLive~\citep{yang2025longlive} & 0.4595 & 0.2437 & 0.0263 & 53.17 & 59.00 & 6.24 & 0.0976 & 0.1840 \\
LongLive Interactive~\citep{yang2025longlive} & \underline{0.5644} & \underline{0.2462} & \underline{0.0307} & \underline{70.35} & \underline{70.06} & \underline{19.28} & \underline{0.2003} & \underline{0.3291} \\
\midrule
\textbf{TimeWeave (Ours)} & \textbf{0.6098} & \textbf{0.2473} & \textbf{0.0332} & \textbf{74.22} & \textbf{78.73} & \textbf{23.39} & \textbf{0.2508} & \textbf{0.3622} \\
\bottomrule
\end{tabular}
\end{table*}

\begin{figure*}[t]
\centering
\includegraphics[width=\textwidth]{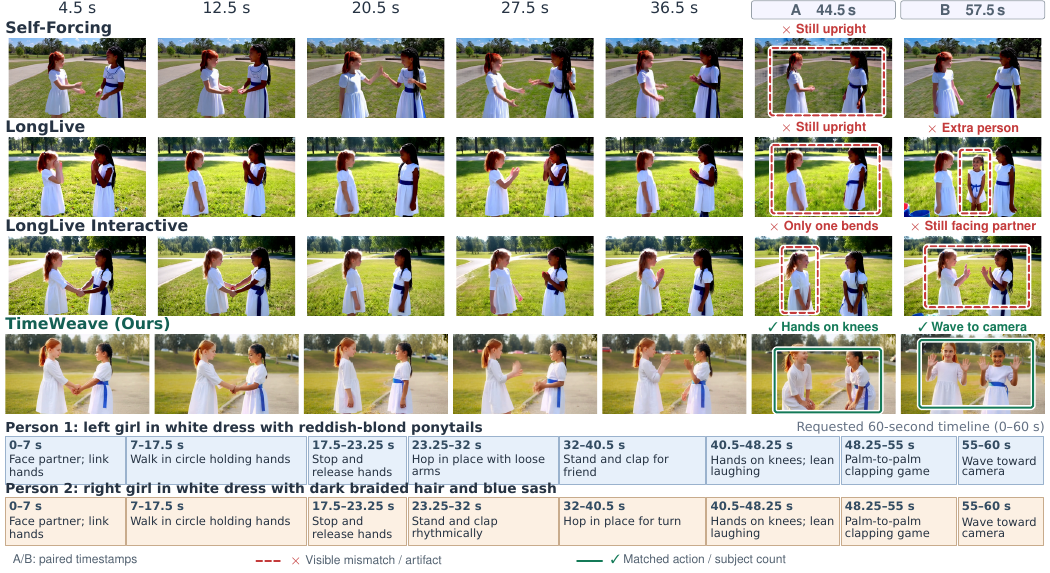}
\caption{\textbf{TimeWeave sustains accurate action timing and participant count
through the end of a 60-second rollout, whereas baselines miss late actions or
hallucinate extra participants.} On two-participant sample 067, TimeWeave executes
both synchronized knee leans at $44.5$\,s (A) and camera waves at
$57.5$\,s (B), while baselines remain upright, lag on an earlier pose,
or introduce a third person. Green solid: matched action; red dashed: mismatch
or artifact; six more examples appear in Appendix~\ref{sec:additional_qualitative}.}
\label{fig:main_60s_comparison}
\end{figure*}

\subsection{Experimental setup}
\label{sec:exp_setup}

\begin{table*}[t]
\caption{\textbf{TimeWeave's advantage over prompt switching and the gain from GCA
both grow with multi-participant concurrency.} Results on 1, 2, and 3
participants (32, 64, and 32 timelines; header percentages indicate time with
$\ge\!2$ overlapping actions; MR and AP in \%, T-mIoU: Time mIoU).}
\label{tab:subject_breakdown}
\centering
\small
\setlength{\tabcolsep}{3.6pt}
\renewcommand{\arraystretch}{1.05}
\begin{tabular}{@{}lrrrrrrrrrrrr@{}}
\toprule
& \multicolumn{4}{c}{\textbf{1 participant} (0\%)}
& \multicolumn{4}{c}{\textbf{2 participants} (57\%)}
& \multicolumn{4}{c}{\textbf{3 participants} (71\%)} \\
\cmidrule(lr){2-5}\cmidrule(lr){6-9}\cmidrule(l){10-13}
\textbf{Method} & TFS & MR & AP & T-mIoU & TFS & MR & AP & T-mIoU & TFS & MR & AP & T-mIoU \\
\midrule
LongLive Interactive & 0.638 & 75.8 & 76.8 & 0.287 & 0.534 & 71.9 & 69.3 & 0.194 & 0.552 & 61.7 & 67.0 & 0.168 \\
TimeWeave w/o RTC & 0.449 & 67.2 & 71.7 & 0.230 & 0.483 & 55.7 & 59.3 & 0.129 & 0.489 & 49.6 & 59.9 & 0.110 \\
TimeWeave w/o GCA & \textbf{0.661} & 76.3 & 78.7 & 0.337 & \textbf{0.562} & 66.3 & 69.0 & 0.193 & 0.621 & 56.1 & 69.1 & 0.189 \\
\midrule
\textbf{TimeWeave} & 0.614 & \textbf{82.4} & \textbf{83.8} & \textbf{0.340} & 0.541 & \textbf{72.8} & \textbf{77.6} & \textbf{0.253} & \textbf{0.744} & \textbf{68.9} & \textbf{77.4} & \textbf{0.205} \\
\bottomrule
\end{tabular}
\end{table*}

\begin{table*}[t]
\caption{\textbf{RTC drives temporal alignment, while GCA substantially
improves motion rationality and action presence.} Ablation on the 128
one-minute timelines under the protocol of Table~\ref{tab:demo_main_results},
removing one component at a time.}
\label{tab:ablation}
\centering
\small
\setlength{\tabcolsep}{4.5pt}
\renewcommand{\arraystretch}{1.05}
\begin{tabular}{@{}lrrrrrrrr@{}}
\toprule
\textbf{Variant} &
\textbf{TFS} &
\textbf{CLIP} &
\textbf{InternVideo2} &
\textbf{MR (\%)} &
\textbf{AP (\%)} &
\textbf{JS (\%)} &
\textbf{Time mIoU} & \textbf{Loc.\ mIoU} \\
\midrule
w/o RTC & 0.4759 & 0.2452 & \textbf{0.0348} & 57.04 & 61.89 & 12.79 & 0.1402 & 0.2685 \\
w/o GCA & 0.6011 & \textbf{0.2477} & 0.0318 & 66.26 & 70.87 & 22.23 & 0.2157 & 0.3571 \\
\midrule
\textbf{Ours (full)} & \textbf{0.6098} & 0.2473 & 0.0332 & \textbf{74.22} & \textbf{78.73} & \textbf{23.39} & \textbf{0.2508} & \textbf{0.3622} \\
\bottomrule
\end{tabular}
\end{table*}

\paragraph{Implementation.}
We build on Wan2.2-TI2V-5B~\citep{wan2025wan22} and use its bidirectional
interval-conditioned variant~\citep{shu2026tie} as the frozen teacher. The
student is trained only on 10-second clips (16\,fps, $1280\times704$): ODE
initialization updates all parameters for 3,000 iterations, and Self-Forcing
trains rank-128 LoRA adapters for 600 iterations on 64 H100 GPUs. At
inference, TimeWeave generates 60\,s videos with four steps per block, an RTC
margin $\rho=4$\,s matching the 10\,s training horizon, and a 41-latent
rolling cache.

\paragraph{Benchmark.}
We use 128 one-minute event timelines with one (32), two (64), or three (32)
participants and 1,532 actions in total (12.0 per timeline, mean duration
7.9\,s). The benchmark stresses concurrency: 62\% of all actions overlap
another action, and two or more actions run in parallel during 57\% and 71\%
of the two- and three-participant timelines. A typical action is shorter
than a training clip, while the timeline is six times longer.

\paragraph{Baselines.}
Self-Forcing~\citep{huang2025selfforcing} and
LongLive~\citep{yang2025longlive} take the full timeline as one timestamped
prompt; LongLive Interactive~\citep{yang2025longlive}, the strongest
temporal-control baseline, switches prompts to the active actions plus scene
and identity text. All methods use official weights and the same
structured scene, identity, and action descriptions.

\paragraph{Metrics.}
The Temporal-Following Score (TFS)~\citep{wang2026tempact} uses
Qwen3-VL~\citep{qwen2025qwen3vl} to rate sampled frames against the timed
reference. CLIP~\citep{radford2021clip} and
InternVideo2~\citep{wang2024internvideo2} measure semantic similarity inside
each requested interval. Motion Rationality (MR) adapts
VBench-2.0~\citep{zheng2025vbench2} to action intervals. For 1,276 adjacent
action pairs, a vision-language judge checks presence (AP), pairwise order
(Joint Success, JS), and temporal span; Time mIoU scores missing actions as
zero and Loc.\ mIoU averages over localized ones, both penalizing early
onsets and lingering actions (Appendix~\ref{sec:evaluation_protocol}).

\subsection{Comparison on one-minute event timelines}
\label{sec:exp_main}

TimeWeave achieves the best score in every column of
Table~\ref{tab:demo_main_results}. Three observations explain the gains.

\paragraph{Continuous intervals outperform discrete prompt switches.}
Packing textual timestamps into a single prompt (Self-Forcing, LongLive)
leaves cross-attention largely blind to event timing (Time mIoU $<0.10$, JS
$<7\%$). LongLive Interactive recovers coarse ordering by switching prompts at
discrete boundaries (JS 19.3\%), yet each segment receives an untimed prompt
that drops continuous onsets, durations, and actions spanning a switch.
Trained only on 10-second clips without minute-long tuning, TimeWeave surpasses
LongLive Interactive on every metric (TFS 0.564 to 0.610, JS 19.3\% to
23.4\%, MR 70.4\% to 74.2\%) by preserving each selected action's continuous
interval on the global timeline.

\paragraph{The gains are in \emph{when}, not only \emph{what}.}
CLIP and InternVideo2 vary little across methods (CLIP 0.242--0.247), as they
score semantic agreement within an interval and barely penalize an action
that appears at the wrong time. Timing-sensitive metrics separate the methods:
over LongLive Interactive, TimeWeave raises AP from 70.1\% to 78.7\% and Time mIoU
from 0.200 to 0.251, while Loc.\ mIoU improves only from 0.329 to 0.362. Much
of the gain therefore comes from actions that are now executed at all, not
merely from tighter boundaries.

\paragraph{The advantage grows with concurrency.}
On single-participant timelines (Table~\ref{tab:subject_breakdown}), actions
are strictly sequential and prompt switching is competitive: LongLive
Interactive even obtains a higher TFS (0.638 vs.\ 0.614), although TimeWeave
localizes actions better. As overlapping actions of several participants
appear, a single active prompt can no longer express them, and the gap widens
to 0.552 vs.\ 0.744 in TFS and 67.0\% vs.\ 77.4\% in AP for three
participants---the exact regime targeted by global-timeline intervals.

\begin{table}[!t]
\caption{\textbf{Human raters prefer TimeWeave across every criterion, with the
largest margins in event fulfillment and timing.} Mean ranking scores in
$[0,100]$ (100/50/0 for 1st/2nd/3rd place; protocol in
Appendix~\ref{sec:user_study}).}
\label{tab:user_study}
\centering
\small
\setlength{\tabcolsep}{2.4pt}
\renewcommand{\arraystretch}{1.05}
\begin{tabular}{@{}lccccc@{}}
\toprule
\textbf{Method} & \textbf{Event} & \textbf{Timing} &
\textbf{Continuity} & \textbf{Quality} & \textbf{Overall} \\
\midrule
Self-Forcing & 2.08 & 2.17 & 1.85 & 1.85 & 0.00 \\
LongLive & \underline{52.08} & \underline{54.35} & \underline{61.11} & \underline{70.37} & \underline{64.81} \\
\midrule
\textbf{TimeWeave} & \textbf{95.83} & \textbf{93.48} & \textbf{87.04} & \textbf{77.78} & \textbf{85.19} \\
\bottomrule
\end{tabular}
\end{table}

\subsection{Human evaluation and qualitative results}
\label{sec:exp_user}

Table~\ref{tab:user_study} ranks TimeWeave first in every criterion. Mirroring
automatic metrics, margins are largest for Event and Timing, smaller for
Continuity, and smallest for Quality (77.8 vs.\ 70.4): raters mainly favor action and
timing fidelity without reduced visual quality.
Figure~\ref{fig:main_60s_comparison} illustrates two failures that accumulate
in long rollouts: late in the minute, the baselines miss the requested
actions or hallucinate a third participant, whereas TimeWeave preserves both
(further examples in Appendix~\ref{sec:additional_qualitative}).

\subsection{Ablation study}
\label{sec:exp_ablation}

Table~\ref{tab:ablation} tests \emph{w/o RTC} by conditioning every block of the
same student on the complete timeline; \emph{w/o GCA} uses an identically trained
student with native interval encoding and full-video support for persistent
descriptions.

\paragraph{RTC routes actions in time.}
Removing RTC drops TFS from 0.610 to 0.476 and Time mIoU from 0.251 to
0.140, placing the full-timeline student below LongLive Interactive on both
metrics. AP also falls from 78.7\% to 61.9\%, despite similar CLIP and
InternVideo2 scores. These results show that local action selection improves
both action presence and temporal alignment. Without RTC, JS remains above
the single-prompt baselines (12.8\% vs.\ 6.2--6.6\%), but rises to 23.4\%
with local selection.

\paragraph{GCA keeps multi-participant actions executable.}
Removing GCA changes overall TFS only slightly (0.610 to 0.601), but lowers
MR by 8.0 and AP by 7.9 percentage points. In
Table~\ref{tab:subject_breakdown}, GCA raises AP by 5--9 points in every group;
MR gains grow from 6.1 (one participant) to 12.8 (three). TFS falls for one and two
participants but rises from 0.621 to 0.744 for three. Thus, GCA improves
action presence and motion rationality across groups, with its clearest TFS
benefit under the highest concurrency.

%% file: 4_conclusion.tex
\section{Conclusion}
\label{sec:conclusion}

TimeWeave generates minute-long videos from explicit event timelines using a
causal generator distilled solely on 10-second clips. Our analysis and
experiments indicate that faithful narrative control far beyond training
requires block conditioning locally isomorphic to short training clips.
RTC selects locally relevant transient events without clipping
or rescaling global intervals; GCA decouples persistent scene and identity
anchors from rollout duration in one shared softmax. Both are parameter-free,
with the largest gains over prompt switching under multi-participant concurrency.

\paragraph{Limitations.}
Time-invariant global scene and participant descriptions suit continuous
single-scene videos but cannot directly express scene transitions, camera cuts,
or persistent appearance changes. RTC extrapolates timelines far beyond
10-second training with actions near training duration; substantially longer
atomic actions remain outside the trained range unless decomposed into shorter
phases. Evolving global states, interactive mid-rollout replanning, and
synchronized audio remain promising future directions.

%% file: 5_supp.tex
\addtocontents{toc}{\protect\clearpage\protect\setcounter{tocdepth}{2}\protect\noindent\protect\textbf{Appendix}\protect\par\protect\nopagebreak\protect\smallskip}
\begingroup
\setcounter{tocdepth}{4}
\makeatletter
\renewcommand*{\l@paragraph}{\@dottedtocline{4}{3.8em}{0em}}
\renewcommand*{\numberline}[1]{#1\hspace{1em}}
\makeatother
\renewcommand{\contentsname}{Contents}
\hypersetup{linktoc=all}
\tableofcontents
\endgroup

\input{8_agent_recaptioning}

\section{Interval-conditioned backbone and temporal translation}
\label{sec:interval_architecture}

This section expands the interval-conditioned cross-attention and global
time-translation property used in Sections~\ref{sec:method_preliminaries},
\ref{sec:method_rtc}, and \ref{sec:method_gca}.

\subsection{Training roles and cross-attention routing}

\begin{figure}[t]
\centering
\includegraphics[width=0.82\textwidth]{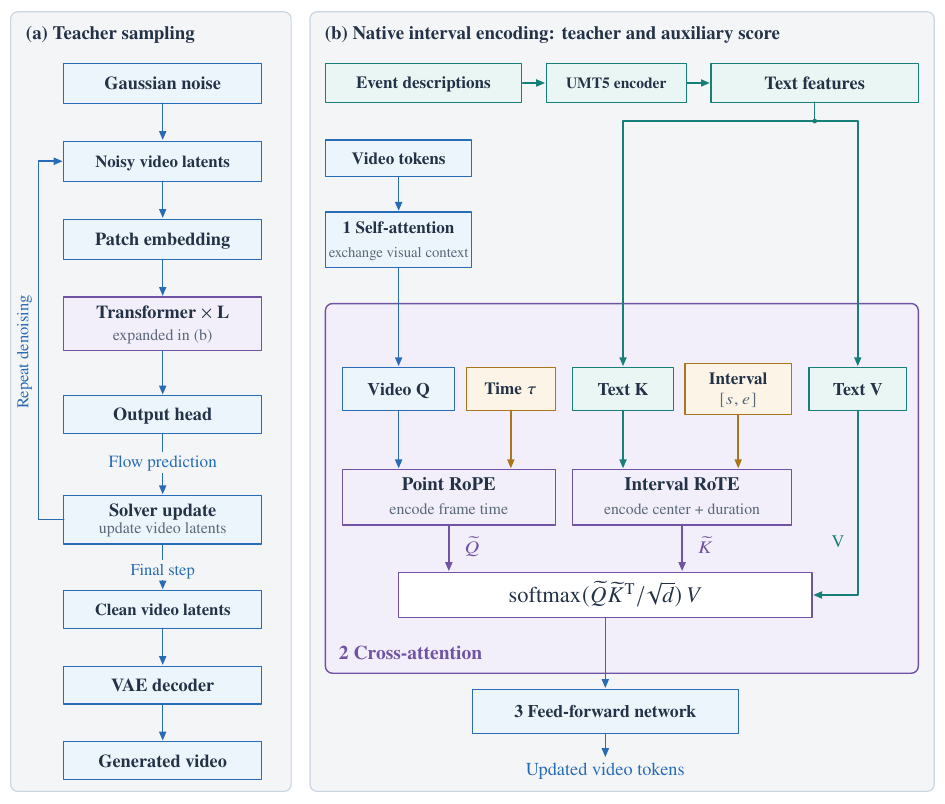}
\caption{\textbf{The teacher and auxiliary score network encode point time on
video queries and interval center and duration on text keys.} (a) Bidirectional
flow-prediction stack and VAE decoding. (b) Transformer block with video
self-attention and interval-conditioned cross-attention ($\widetilde Q$:
RoPE-encoded queries; $\widetilde K$: RoTE-encoded keys; $V$: unmodified text
values; gold boxes indicate physical time). The student's untimed global branch
is defined in \eqref{eq:gca_cross_attention}.}
\label{fig:interval_architecture}
\end{figure}

Figure~\ref{fig:interval_architecture} illustrates the interval-conditioned
backbone~\citep{shu2026tie} shared across the frozen teacher and the auxiliary
score network. In bidirectional native interval encoding, every video query at
frame time $\tau$ is rotated by point-time rotary embeddings (RoPE), every text
key with interval $[s,e]$ is rotated and modulated by interval center $c=(s+e)/2$
and half-duration $r=(e-s)/2$ (RoTE), and text values remain untimed. During
teacher classifier-free guidance, only the conditional branch carries interval
metadata, while the unconditional branch receives an empty negative prompt.

Table~\ref{tab:training_roles} summarizes how the causal student differs from
the bidirectional score models. Reusing the exact backbone projections, the
student replaces bidirectional video self-attention with block-causal attention
over a rolling visual cache and routes persistent anchors $\mathcal{G}$ (along
with padding tokens) through the untimed branch of
\eqref{eq:gca_cross_attention}. Concatenating queries as
$[\mathbf{q},\mathbf{R}(\tau)\mathbf{q}]$, persistent keys as
$[\mathbf{k},\mathbf{0}]$, and action keys as
$[\mathbf{0},\mathbf{R}(c)\mathbf{D}(r)\mathbf{k}]$ with zero-padded values
computes \eqref{eq:gca_cross_attention} in a single standard attention call at
softmax scale $1/\sqrt{d}$ without adding parameters.

\par\medskip
\noindent\begin{minipage}{\textwidth}
\centering
\captionof{table}{\textbf{GCA modifies only the causal student's text cross-attention,
while the teacher and auxiliary score model retain native interval encoding.}
Attention masks, conditioning modes, and trainable parameters across training
roles.}
\label{tab:training_roles}
\small
\setlength{\tabcolsep}{4.5pt}
\renewcommand{\arraystretch}{1.1}
\begin{tabular}{@{}llll@{}}
\toprule
\textbf{Role} & \textbf{Video attention} & \textbf{Text conditioning} & \textbf{Updated parameters}\\
\midrule
ODE student & Block-causal & GCA + action interval encoding & Full model\\
Self-Forcing generator & Block-causal & GCA + action interval encoding & LoRA\\
ODE / Self-Forcing teacher & Bidirectional & Native interval encoding & Frozen\\
Self-Forcing auxiliary score & Bidirectional & Native interval encoding & LoRA\\
\bottomrule
\end{tabular}
\end{minipage}
\par\medskip

\subsection{Interval encoding and global temporal translation}
\label{sec:interval_translation_details}

For an attention head of even width $d$ ($M=d/2$ rotary frequency pairs
$\{\omega_m\}_{m=0}^{M-1}$ with temporal scale $\gamma$), pre-rotary content
vectors $\mathbf{q},\mathbf{k}\in\mathbb{R}^d$, and an action interval
$[s,e]$ with center $c=(s+e)/2$ and half-duration $r=(e-s)/2$, let
$\mathbf{R}(t)$ denote the block-diagonal $2\times 2$ rotary matrix rotating
pair $m$ by $\gamma\omega_m t$. The normalized duration
modulation~\citep{shu2026tie} is
\begin{equation}
\mathbf{D}(r)=\operatorname{diag}\!\left(
\frac{\operatorname{sinc}(\gamma\omega_0 r)}{C_r}\mathbf{I}_2,\ldots,
\frac{\operatorname{sinc}(\gamma\omega_{M-1} r)}{C_r}\mathbf{I}_2\right),
\qquad
C_r=\frac{1}{M}\sum_{m=0}^{M-1}\operatorname{sinc}(\gamma\omega_m r),
\label{eq:supp_duration_mod}
\end{equation}
where $\operatorname{sinc}(x)=\sin(x)/x$ is continuously extended to $1$ at
$x=0$ and $C_r\ne 0$. Because rotary blocks satisfy
$\mathbf{R}(\tau)^\top\mathbf{R}(c)=\mathbf{R}(c-\tau)$, the interval-conditioned
cross-attention logit in \eqref{eq:interval_logit} evaluates to
\begin{equation}
\ell_{\mathrm{int}}(\mathbf{q},\mathbf{k};\tau,[s,e])
=\frac{1}{\sqrt{d}}\,\mathbf{q}^{\top}\mathbf{R}(c-\tau)\mathbf{D}(r)\mathbf{k}.
\end{equation}
Shifting both the query time and action interval by a common offset $\Delta$
maps $(\tau,c,r)\mapsto(\tau+\Delta,c+\Delta,r)$, leaving both $c-\tau$ and
$\mathbf{D}(r)$ invariant and proving \eqref{eq:time_translation}. Meanwhile,
persistent logits $\ell_{g}=d^{-1/2}\mathbf{q}^{\top}\mathbf{k}$ in
\eqref{eq:gca_cross_attention} depend on neither $\tau$ nor total rollout
length $T$. Both statements characterize the explicit positional transforms at
fixed content features; changing the selected text subset or visual history
still alters the full attention output.

\input{9_training_inference_details}

\input{6_eval_details}

\input{7_user_study}

\input{11_qualitative_comparisons}

%% file: 8_agent_recaptioning.tex
\section{Agent-based recaptioning and timeline construction}
\label{sec:agent_recaptioning}

Following Section~\ref{sec:method_timeline}, a language-model agent converts a
narrative prompt and target duration $T$ into a structured timeline
$\mathcal{C}=(\mathcal{G},\mathcal{E})$ that explicitly separates
time-invariant context $\mathcal{G}$ from timed, subject-bound actions
$\mathcal{E}=\{(u_i,d_i,s_i,e_i)\}_{i=1}^{N}$. We apply the same structural
representation to both short training clips and minute-long evaluation prompts.

\subsection{Semantic decomposition and multi-track consistency}

The agent extracts invariant scene setting and participant appearance traits into
$\mathcal{G}$ without timestamps, while assigning postures, state changes, and
observable movements to $\mathcal{E}$ with explicit participant identifiers
$u_i$. Persistent descriptions never assert transient states that a subsequent
action alters, and each action clause $d_i$ names its acting participant and
visible object motion directly so it remains self-contained under rolling
selection. Rather than partitioning the rollout into equal-length segments or
inferring persistence from duration heuristics, the agent assigns distinct role
tags to persistent and timed entries and chooses $[s_i,e_i]\subseteq[0,T]$ to
reflect plausible preparation, execution, and recovery phases.

Across concurrent tracks, the agent enforces physical and causal coherence
before accepting a timeline. Actions involving shared objects or bodily contact
must agree on object possession and hand availability, preventing a single
participant from performing mutually incompatible concurrent motions. Joint
multi-participant interactions---such as passing an object, holding a shared prop,
or synchronizing a gesture---are represented by time-aligned action records on
the participating tracks whose intervals overlap during contact or coordination.

\subsection{One-minute multi-participant benchmark construction}

The 128 one-minute evaluation timelines (32 one-, 64 two-, and 32
three-participant scenes; 1,532 actions in total, averaging 12.0 actions per
timeline with a mean duration of 7.9\,s) follow this exact decomposition. Each
60-second prompt specifies a persistent setting and anchored participants, then
composes compatible sequential, staggered, and concurrent actions into a
coherent minute-long narrative---such as pouring a beverage, stirring, taking a
bite, wiping hands, and conversing---rather than unnaturally stretching single
actions to fill 60 seconds.
All timelines pass pre-generation checks on interval bounds, participant
continuity, and causal ordering; no generated-video scores are used to filter
or select prompts.

%% file: 9_training_inference_details.tex
\section{Training and long-rollout inference}
\label{sec:training_inference_details}

This section provides the exact two-stage 10-second distillation recipe and the
block-causal minute-long inference schedule summarized in
Section~\ref{sec:method_distill} and Section~\ref{sec:exp_setup}.

\subsection{Stage 1: ODE initialization}
\label{sec:training_ode}

We build on Wan2.2-TI2V-5B~\citep{wan2025wan22} and use its bidirectional
interval-conditioned variant~\citep{shu2026tie} as a frozen teacher. At 16\,fps
and $1280\times 704$ resolution with temporal stride four, each 10-second clip
spans 41 video latents (161 decoded frames), partitioned into causal blocks of
$[5,6,6,6,6,6,6]$ latents. Latent query times $\tau_j$ equal cell centers
$[0,1/f]$ for $j=0$ and $[(4j-3)/f,(4j+1)/f]$ for $j>0$ at frame rate $f$.

From 4,000 ten-second source timelines (Table~\ref{tab:dataset_inventory}), the
teacher integrates 48 Euler steps with flow shift 5 and classifier-free guidance
scale 5, storing intermediate states $\{\mathbf{z}_{\sigma}^{\mathrm{T}}\}$ and
clean endpoint $\mathbf{z}_0^{\mathrm{T}}$ at model timesteps
$\{1000,937.5,833.3333,625,0\}$. Initializing from teacher weights, the student
converts video self-attention to block-causal masking and enables GCA on
persistent descriptions while keeping all 10-second clip events visible. For
each causal block $b$, we independently sample a trajectory state at noise level
$\sigma_b$ into $\widetilde{\mathbf{z}}$ and train all student parameters to
regress the clean endpoint:
\begin{equation}
\mathcal{L}_{\mathrm{ODE}}
=\mathbb{E}\!\left[
\frac{\sum_b m_b\left\|\mathbf{D}_{\theta,b}(\widetilde{\mathbf{z}},
\boldsymbol{\sigma},\mathcal{C})-\mathbf{z}_{0,b}^{\mathrm{T}}\right\|_2^2}
{\sum_b m_b n_b}\right],
\qquad m_b=\mathbf{1}[\sigma_b>0],
\label{eq:method_ode}
\end{equation}
where $n_b$ counts scalar entries in block $b$. Initialization runs for 3,000
AdamW steps (global batch size 128 across 64 H100 GPUs, constant learning rate
$2\times 10^{-6}$, weight decay 0.01, gradient clipping at 10, no warmup or EMA),
with BF16 network compute and FP64 physical-time metadata.

\subsection{Stage 2: Self-Forcing distribution matching}
\label{sec:training_sf}

Starting from the 3,000-step ODE checkpoint, we perform rollout-based
distribution matching distillation~\citep{yin2024dmd,huang2025selfforcing} on
172,478 eligible 10-second timelines. Fresh rank-128 LoRA adapters~\citep{hu2022lora}
($\alpha=128$, zero dropout) are attached to both the causal student generator
and a bidirectional flow-matching~\citep{lipman2023flowmatching} auxiliary score
model initialized from the teacher, while base weights and the real-score
teacher remain frozen.

At each rollout block, the generator executes a 4-step clean-prediction and
renoising trajectory at timesteps $[1000,937.5,833.3333,625]$ without
classifier-free guidance: intermediate prediction $\widehat{\mathbf{z}}_{0,i}$
is renoised as
$\mathbf{z}_{\sigma_{i+1}}=(1-\sigma_{i+1})\widehat{\mathbf{z}}_{0,i}
+\sigma_{i+1}\boldsymbol{\epsilon}_i$, followed by a clean timestep-zero pass
that writes block keys and values into a 41-latent KV cache with a 5-latent
attention sink~\citep{xiao2024streamingllm}. One denoising step per rollout
receives supervision, with prior steps and cached historical blocks detached.
Let $\widehat{\mathbf{z}}$ be the generated clip and
$\mathbf{z}_{\sigma}=(1-\sigma)\widehat{\mathbf{z}}+\sigma\boldsymbol{\epsilon}$
its renoised input at a shift-5 timestep clamped to $[20,980]$. Comparing the
guided teacher $\mathbf{D}_{\mathrm{T}}$ (CFG scale 4) against the conditional
auxiliary score prediction $\mathbf{D}_{\phi}$, we optimize
\begin{equation}
\mathbf{g}_n=\frac{\mathbf{D}_{\phi,n}-\mathbf{D}_{\mathrm{T},n}}
{\max\!\left(\operatorname{mean}_{T,C,H,W}
|\widehat{\mathbf{z}}_n-\mathbf{D}_{\mathrm{T},n}|,\;10^{-6}\right)},
\qquad
\mathcal{L}_{\mathrm{DMD}}
=\frac{1}{2}\operatorname{MSE}\!\left(\widehat{\mathbf{z}},
\operatorname{sg}[\widehat{\mathbf{z}}-\mathbf{g}]\right).
\label{eq:method_dmd}
\end{equation}
Training runs for 600 outer steps on 64 H100 GPUs at global batch size 64: the
auxiliary score updates every step (learning rate $2\times 10^{-6}$) and the
generator updates once every five steps (120 generator updates total, learning
rate $10^{-5}$), both using AdamW with $(\beta_1,\beta_2)=(0,0.999)$ and
weight decay 0.01.

\subsection{Minute-long causal inference}
\label{sec:inference_details}

At inference, TimeWeave generates 60-second videos (241 video latents, 961 frames
at 16\,fps and $1280\times 704$) block by block---an initial 5-latent block,
thirty-nine 6-latent (1.5\,s) blocks, and a final 2-latent tail block---using
four denoising steps per block and a timestep-zero context write into the
41-latent rolling visual KV cache with a 5-latent attention
sink~\citep{xiao2024streamingllm}. With RTC margin $\rho=4$\,s, each interior
6-latent block spans an active conditioning window $W_k$ of $9.5$\,s, matching
the 10-second training horizon. Selection precedes UMT5 text encoding:
persistent anchors $\mathcal{G}$ and selected actions
$\mathcal{C}_k\setminus\mathcal{G}$ are repacked in source order while
retaining their unclipped, unscaled global intervals $[s_i,e_i]\subseteq[0,60]$,
and encoded text representations are cached whenever consecutive blocks share an
identical subset $\mathcal{C}_k$.

%% file: 6_eval_details.tex
\section{Datasets and evaluation details}
\label{sec:evaluation_protocol}

This section documents the prompt cohorts, baseline inference configurations,
and automatic metric definitions underlying Tables~\ref{tab:demo_main_results},
\ref{tab:subject_breakdown}, and \ref{tab:ablation}.

\subsection{Corpus inventory and baseline conditioning}
\label{sec:evaluation_inputs}

Table~\ref{tab:dataset_inventory} summarizes the 10-second distillation sets
and the 128 one-minute evaluation timelines (32 one-, 64 two-, and 32
three-participant scenes containing 1,532 action intervals with boundaries on a
0.25\,s grid). Every method is evaluated across all 128 timelines at 16\,fps
over a 60-second rollout (961 frames, 241 latents) using fixed seed 4042, four
denoising steps per block, and an empty negative prompt. All three baselines
run with their official Wan2.1-1.3B weights at their native $832\times 480$
resolution with 3-latent blocks (81 blocks, sliced to the first 241
latents)~\citep{huang2025selfforcing,yang2025longlive},
using LongLive's 12-latent rolling window and 3-latent attention sink for both
LongLive variants (the official checkpoints released for these methods). Our
same-backbone ablation in Table~\ref{tab:ablation} confirms that the
temporal-following gains stem from RTC and GCA rather than model scale alone:
removing RTC drops the 5B student's TFS to 0.4759, well below LongLive
Interactive (0.5644).

All methods consume the same structured scene, participant, and action
descriptions. Self-Forcing~\citep{huang2025selfforcing} and standard
LongLive~\citep{yang2025longlive} receive the complete one-minute schedule as
one prompt with decimal timestamps, using compact phrasing that preserves all
scene, participant, and action content so the full prompt fits inside the
512-token encoder budget without truncation. LongLive
Interactive~\citep{yang2025longlive} updates its prompt at each block midpoint
to the currently active actions alongside persistent scene and participant text.
TimeWeave retains the complete persistent context via GCA and filters actions per
block via RTC ($\rho=4$\,s).

\par\medskip
\noindent\begin{minipage}{\textwidth}
\centering
\captionof{table}{\textbf{TimeWeave is distilled exclusively on 10-second timeline
conditions and evaluated on 60-second rollouts.} Condition counts and durations
across training, validation, and evaluation sets.}
\label{tab:dataset_inventory}
\small
\setlength{\tabcolsep}{4.5pt}
\renewcommand{\arraystretch}{1.1}
\begin{tabular}{@{}lrr@{}}
\toprule
\textbf{Use} & \textbf{Conditions} & \textbf{Duration (s)} \\
\midrule
Eligible Self-Forcing training pool & 172,478 & 10 \\
ODE initialization & 4,000 & 10 \\
ODE validation & 128 & 10 \\
Main automatic comparison & 128 & 60 \\
\bottomrule
\end{tabular}
\end{minipage}
\par\medskip

\subsection{Automatic evaluation metrics}
\label{sec:tfs_protocol}

\paragraph{Temporal-Following Score (TFS).}
We adapt TempAct's framewise evaluation rubric~\citep{wang2026tempact} with
Qwen3-VL-8B-Instruct~\citep{qwen2025qwen3vl} under deterministic decoding.
Forty frames are sampled uniformly across the 60-second rollout (1.5\,s
spacing) at a shared evaluation resolution and paired with explicit frame
timestamps and the full timed reference. The judge outputs six $[0,10]$
sub-scores normalized to $[0,1]$ and combined with TempAct's published weights:
\begin{equation}
\mathrm{TFS}=0.20\overline{F}+0.30G+0.20O+0.10P+0.10C+0.10A,
\label{eq:eval_tfs}
\end{equation}
where $\overline{F}$ is the frame-level mean, $G$ global assessment, $O$
temporal order, $P$ physical plausibility, $C$ visual consistency, and $A$ prompt
alignment. Table~\ref{tab:tfs_components} reports each unweighted component
across all 128 timelines.

\par\medskip
\noindent\begin{minipage}{\textwidth}
\centering
\captionof{table}{\textbf{TimeWeave leads on every sub-score of the Temporal-Following
Score (TFS).} Unweighted component scores in $[0,1]$ and their TFS weights on
the 128 one-minute timelines.}
\label{tab:tfs_components}
\small
\setlength{\tabcolsep}{4.5pt}
\renewcommand{\arraystretch}{1.1}
\begin{tabular}{@{}lrrrrrrr@{}}
\toprule
\textbf{Method} & \textbf{TFS} & \shortstack{$\bm{\overline F}$\\\textbf{20\%}} &
\shortstack{$\bm{G}$\\\textbf{30\%}} & \shortstack{$\bm{O}$\\\textbf{20\%}} &
\shortstack{$\bm{P}$\\\textbf{10\%}} & \shortstack{$\bm{C}$\\\textbf{10\%}} &
\shortstack{$\bm{A}$\\\textbf{10\%}} \\
\midrule
Self-Forcing~\citep{huang2025selfforcing} & 0.3824 & 0.6304 & 0.2984 & 0.3289 & 0.3578 & 0.3477 & 0.3047 \\
LongLive~\citep{yang2025longlive} & 0.4595 & 0.6724 & 0.3750 & 0.4273 & 0.4516 & 0.4492 & 0.3695 \\
LongLive Interactive~\citep{yang2025longlive} & \underline{0.5644} & \underline{0.7760} & \underline{0.4828} & \underline{0.5188} & \underline{0.5695} & \underline{0.5633} & \underline{0.4734} \\
\midrule
\textbf{TimeWeave (Ours)} & \textbf{0.6098} & \textbf{0.8511} & \textbf{0.5164} & \textbf{0.5680} & \textbf{0.6008} & \textbf{0.6000} & \textbf{0.5094} \\
\bottomrule
\end{tabular}
\end{minipage}
\par\medskip

\paragraph{Interval semantic similarity and Motion Rationality.}
Within each requested action interval $[s_e,e_e)$, CLIP ViT-L/14~\citep{radford2021clip}
(nearest frame at each 0.25\,s bin) and InternVideo2 Stage2-6B~\citep{wang2024internvideo2}
(4-frame 1\,s support centered on each bin) measure raw cosine similarity
against the action text and referenced participant identity, averaged equally
over actions per video and then across all 128 videos. Motion Rationality (MR)
adapts VBench-2.0's binary conjunction~\citep{zheng2025vbench2} to each action
interval: LLaVA-Video-7B-Qwen2~\citep{zhang2024llavavideo} inspects 64
uniformly sampled frames inside $[s_e,e_e)$ and answers three independent yes/no
questions verifying (1) execution of the requested action, (2) plausible human
body poses and continuous motion, and (3) plausible object contact without
interpenetration. An action passes only when all three answers are yes, and MR
averages the per-video pass rate in percent across all 128 videos.

\paragraph{Adjacent-action presence, ordering, and temporal localization.}
Sorting each participant's timeline yields 1,276 consecutive non-identical
action pairs $(A,B)$ with $e_A\le s_B$ (2,552 pair-context action
observations). For each pair window $[s_A,e_B]$, Qwen3-VL-8B-Instruct inspects
4\,fps video frames ($576\times 320$ canvas) given only randomized \texttt{X}/\texttt{Y}
labels for the source-derived core actions---withholding target timestamps and
expected order. Stage 1 verifies whether each dynamic action occurs (static holding alone does
not count as execution), yielding the Action Presence Rate (AP). Stage 2
localizes the observed execution interval $[s^\ast,e^\ast]$ for each detected
action; Loc.\ mIoU averages temporal IoU against $[s,e]$ over localized
actions, while Time mIoU assigns zero to absent actions, so both metrics
directly penalize premature starts and lingering actions. A pair achieves
Joint Success (JS) when both actions are localized in the requested order with
$s_A^\ast < s_B^\ast$ and $e_A^\ast \le s_B^\ast + 0.25$\,s, reported as a
percentage in Table~\ref{tab:demo_main_results}.

%% file: 7_user_study.tex
\clearpage
\section{Human evaluation protocol}
\label{sec:user_study}

This section documents the stimuli, blind interface, and ranking aggregation
underlying Table~\ref{tab:user_study}, which compares TimeWeave against
Self-Forcing and LongLive across ten benchmark scenes.

\subsection{Stimuli and blind viewing procedure}

Each trial compares synchronized 60-second (16\,fps) videos of the same scene,
anonymized as A/B/C and cyclically permuted across sessions so each method
occupies every slot equally often. Raters view the scene and participant
descriptions, interval-timed action subtitles, and full timeline schedule, and
must watch each clip through before submitting a ranking.

\subsection{Evaluation criteria and ranking aggregation}

Table~\ref{tab:user_study_criteria} lists the five criteria rated independently
per trial. Raters rank A, B, and C with ties permitted, or select
\emph{cannot judge}; playback errors are logged separately and excluded
rather than penalized as ties.

\par\medskip
\noindent\begin{minipage}{\textwidth}
\centering
\captionof{table}{\textbf{The human study evaluates overall preference alongside event
fulfillment, timing, continuity, and visual quality.} Exact rater instructions
in questionnaire order.}
\label{tab:user_study_criteria}
\small
\setlength{\tabcolsep}{4.5pt}
\renewcommand{\arraystretch}{1.1}
\begin{tabular}{@{}p{0.14\linewidth}p{0.82\linewidth}@{}}
\toprule
\textbf{Criterion} & \textbf{Instruction} \\
\midrule
Overall & Rank the videos by overall preference, considering both the
requested scene/actions and visual quality. \\
Event & Ignoring exact timing, compare whether the correct subjects
perform the requested actions. Consider missing actions, incorrect
actions, and actions performed by the wrong subject. \\
Timing & Compare approximate action onsets, offsets, durations, order,
and overlap against the requested intervals. Frame-by-frame measurement
is not required. \\
Continuity & Compare the stability of people, objects, and the scene,
and the naturalness of transitions. Consider extra or missing people,
sudden appearances/disappearances, identity changes, and abrupt object
or background changes. \\
Quality & Ignoring prompt agreement, compare visual fidelity and
naturalness of motion, including deformation, flicker, blur, and
abnormal movement. \\
\bottomrule
\end{tabular}
\end{minipage}
\par\medskip

For criterion $c$ and method $m$, let $\mathcal{V}_c$ be valid rankings and
$r_{imc}\in[1,3]$ the occupied rank (averaged for ties).
Table~\ref{tab:user_study} reports the mean normalized score
$\overline{q}_{mc}=\frac{1}{|\mathcal{V}_c|}\sum_{i\in\mathcal{V}_c}50\,(3-r_{imc})\in[0,100]$,
giving 100/50/0 points for 1st/2nd/3rd place (75/75/0 for a top tie,
100/25/25 for a bottom tie, and 50/50/50 for a three-way tie). Excluding one
technical failure and cannot-judge entries, the study aggregates 27 completed
rankings across all ten scenes ($|\mathcal{V}_c|=24, 23, 27, 27, 27$ for
\emph{Event}, \emph{Timing}, \emph{Continuity}, \emph{Quality}, and
\emph{Overall}).

%% file: 11_qualitative_comparisons.tex
\clearpage
\section{Additional qualitative comparisons}
\label{sec:additional_qualitative}
\noindent Six additional examples complement
Figure~\ref{fig:main_60s_comparison}, using the same shared timestamps
and red/green annotation convention.
\par\vspace{2pt}
\begingroup
\captionsetup{font=small,skip=2pt}
\newcommand{\suppcomparison}[1]{\includegraphics[width=0.95\textwidth]{figures/qualitative_annotations/#1.pdf}}
\noindent\begin{minipage}{\textwidth}
\centering
\suppcomparison{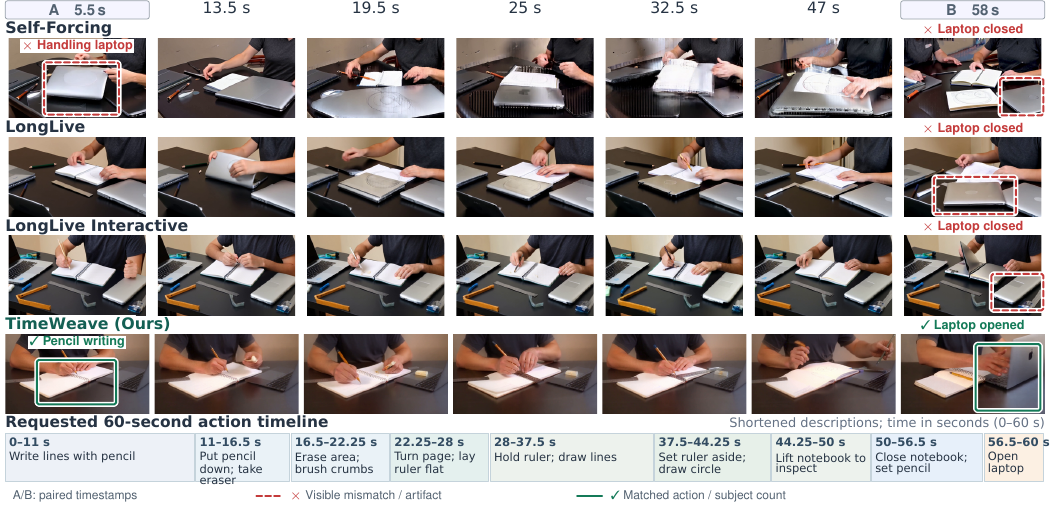}
\captionof{figure}{\textbf{TimeWeave follows sequential desk actions through 58\,s,
whereas baselines trigger late actions prematurely or omit them.}
Single-subject sample 013 at $5.5$\,s (A, writing with a pencil) and $58$\,s
(B, opening the laptop).}
\label{fig:appendix_notebook}
\end{minipage}

\vspace{10pt}
\noindent\begin{minipage}{\textwidth}
\centering
\suppcomparison{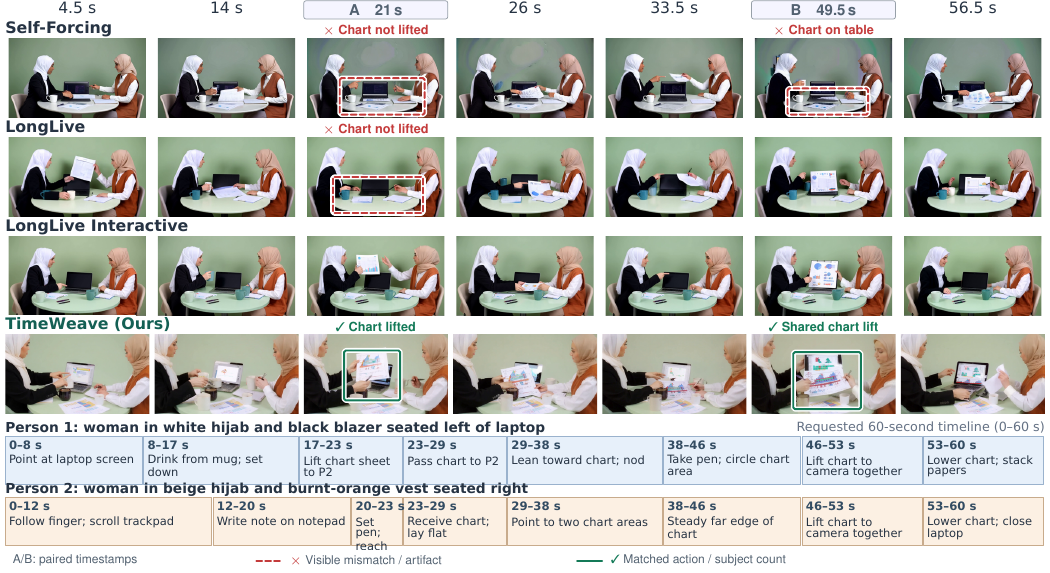}
\captionof{figure}{\textbf{TimeWeave distinguishes individual and shared object
manipulation at their prescribed intervals.} Two-subject sample 041 at $21$\,s
(A, individual chart lift) and $49.5$\,s (B, shared lift); Self-Forcing and
LongLive leave the chart on the table.}
\label{fig:appendix_laptop_chart}
\end{minipage}

\clearpage
\noindent\begin{minipage}{\textwidth}
\centering
\suppcomparison{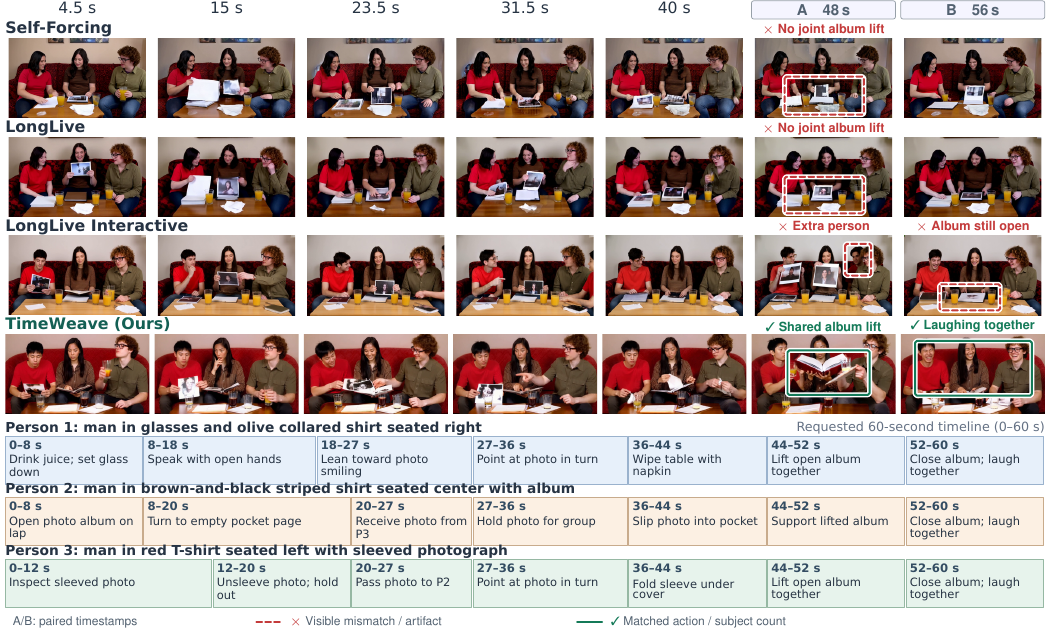}
\captionof{figure}{\textbf{TimeWeave coordinates three participants across
sequential shared actions without identity drift.} Three-subject sample 106 at
$48$\,s (A, shared album lift) and $56$\,s (B, laughing together); baselines
miss the lift, add a fourth person, or keep the album open.}
\label{fig:appendix_sofa}
\end{minipage}

\vspace{12pt}
\noindent\begin{minipage}{\textwidth}
\centering
\suppcomparison{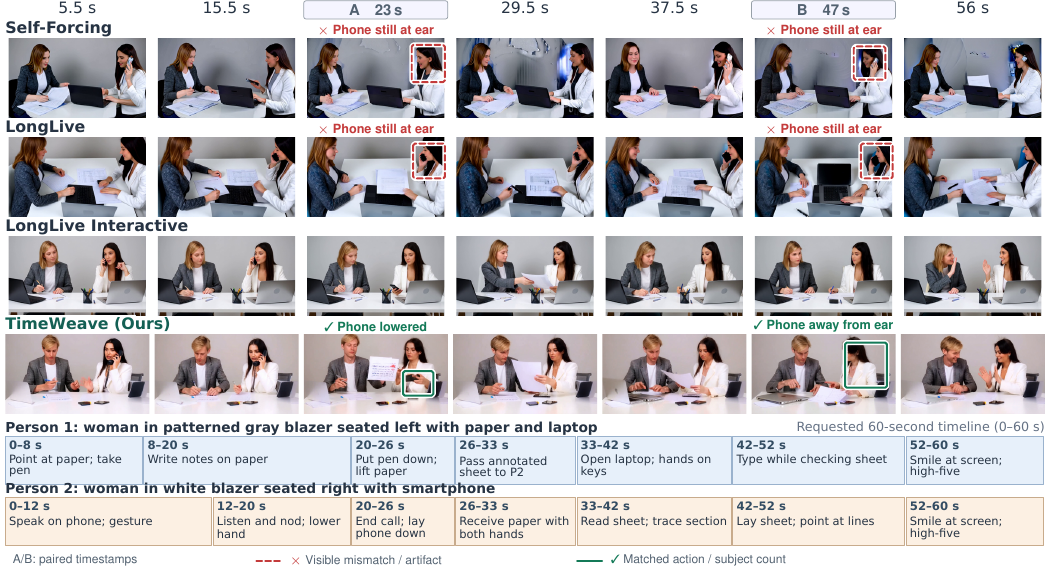}
\captionof{figure}{\textbf{TimeWeave cleanly terminates completed actions instead
of letting earlier poses persist.} Two-subject sample 047 (call ends at
20--26\,s): TimeWeave lowers the phone at $23$\,s (A) and shifts to shared notes
at $47$\,s (B), whereas Self-Forcing and LongLive keep the phone at the ear.}
\label{fig:appendix_finish_call}
\end{minipage}

\clearpage
\noindent\begin{minipage}{\textwidth}
\centering
\suppcomparison{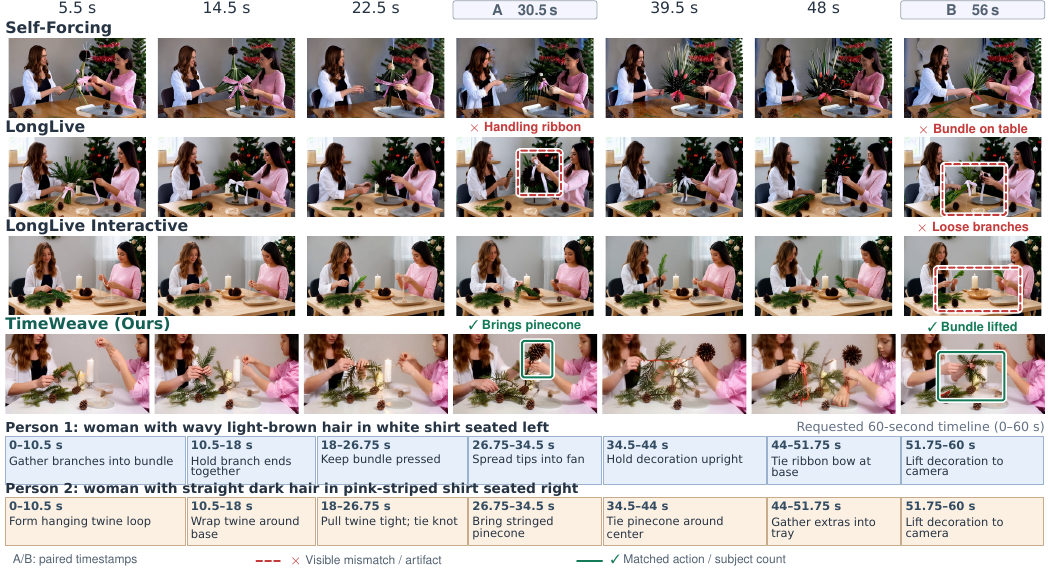}
\captionof{figure}{\textbf{TimeWeave executes fine-grained multi-step assembly on
schedule.} Two-subject sample 058 at $30.5$\,s (A, adding a pinecone) and
$56$\,s (B, holding up the finished bundle); baselines handle ribbon early or
leave loose branches at $56$\,s.}
\label{fig:appendix_evergreen}
\end{minipage}

\vspace{12pt}
\noindent\begin{minipage}{\textwidth}
\centering
\suppcomparison{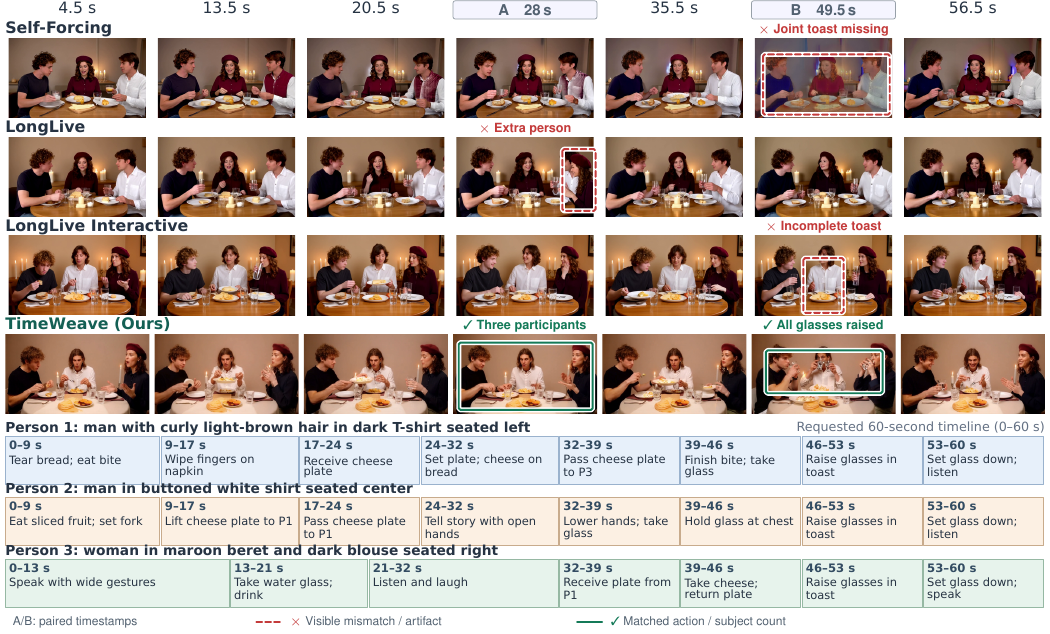}
\captionof{figure}{\textbf{TimeWeave preserves three distinct participants and
synchronizes their joint late-stage action.} Three-subject sample 105 at
$28$\,s (A) and $49.5$\,s (B, three-way toast); LongLive introduces a fourth
person, and baselines miss or partially execute the toast.}
\label{fig:appendix_supper_toast}
\end{minipage}
\endgroup